# PsyCogSim: Creating and Evaluating Psychiatry Interview Transcript Generation using Cognitive Model based Synthetic Patient Simulation

Akshaj Sachdeva [1,2], Jeffrey LeDue [1,2], Federico Bolanos [1,2], Joseph Tham [1,3], Timothy H. Murphy [1,2]

1- Department of Psychiatry, Faculty of Medicine, University of British Columbia, Vancouver, BC, Canada

2- Djavad Mowafaghian Centre for Brain Health, University of British Columbia, Vancouver, BC, Canada

3- BC Neuropsychiatry Program, Faculty of Medicine, University of British Columbia, Vancouver, BC, Canada

# Abstract

Large Language Model (LLM) based simulated patients can scale psychiatric interview research and training, but many lack stable psychological mechanisms across turns. We present PsyCogSim, a multi-agent synthetic psychiatric interview system that uses a cognitive behavioral therapy (CBT)-informed cognitive model. The cognitive model guides emotional appraisal, disclosure, avoidance, defensiveness, coping, and interpersonal sensitivity. We generate matched transcripts with and without the cognitive-model (CM) conditioning from identical patient profiles and evaluate them across 11 ordinal dimensions, including relational integration, developmental linkage, embodied affect, and functional specificity using LLM judges. We fit cumulative link mixed models, accounting for patient profile clustering, evaluation temperature, and transcript length. CM conditioning was associated with better ordinal ratings as per our pre-defined evaluation rubric in 10 of 11 dimensions, with estimated odds ratios ranging from 1.78 to 15.29 (median: 2.94). Transcript length showed small associations with ratings in 10 of 11 dimensions, with odds ratios ranging from 0.98 to 1.06. We benchmarked PsyCogSim against Carl Rogers psychotherapy transcripts, PsyCo Diagnosis synthetic transcripts, and National Public Radio transcripts. PsyCogSim yielded mixed results against Carl Rogers’ transcripts: higher ratings in 2 of 11 dimensions, lower in 4, and no significant difference in 5. PsyCogSim received higher ratings than PsyCo Diagnosis transcripts in all 11 dimensions and higher ratings than generalist NPR transcripts in 9 of 11 dimensions. Findings suggest that CBT-informed cognitive formulations can increase the psychological coherence and depth of multi-turn synthetic psychiatric interviews. Given the reliance on LLM judges and small comparator samples, independent validation by clinical raters is needed.

# 1. Introduction

Psychiatric interviews are central to clinical assessments, case formulations, treatment planning, and the building of therapeutic relationships [1] . Unlike brief symptom checklists, they require clinicians to connect symptoms with context, relationships, affect, behavior, personal history, and the patient’s interpretation of events [2]. Clinical training and research could therefore benefit from controlled, repeatable ways to study multi-turn interviews [3]. However, access to real psychiatric interview material is limited by privacy, consent, governance, and the practical difficulties of collecting and sharing sensitive conversations [4]. Simulated patients can provide standardized material for education, research, and system testing [5]. Synthetic dialogues may also allow researchers to control patient characteristics and interview conditions while generating comparable interactions [6].

Large language models (LLMs) can produce fluent, realistic, context-sensitive dialogue for synthetic patient simulations [6]. Simple diagnostic labels or static profiles may not be enough to explain how a simulated patient interprets events, manages distress, decides what to disclose, or how it responds to interpersonal cues over time. In longer conversations, profile-based systems may become generic, inconsistent, repetitive, or weakly connected to relationships, developmental history, bodily affect, coping, and real-world consequences [6–8]. Cognitive models (CMs), which are frameworks explaining thoughts, perceptions, and beliefs, offer one way to organize these processes. In Cognitive Behavioral Therapy (CBT)-informed formulations, elements of cognitive models including automatic thoughts and situation-specific appraisals are shaped by intermediate assumptions and more enduring beliefs or schemas [9]. A formulation can therefore connect triggers, interpretations, emotional and bodily responses, coping patterns, interpersonal expectations, and self-evaluative themes [10].

For this synthetic patient simulation, the inclusion of a CM is not to deliver CBT or explicitly name psychological concepts [11]. Instead, a CM can function as an implicit guide for response generation: shaping what the patient experiences as threatening, how ambiguous events are interpreted, what is avoided or disclosed, and how present concerns connect to relationships and prior experiences [9]. This approach may provide more continuity than unconstrained role-play without requiring a fixed script [12].

Building from our previous work, we developed **PsyCogSim**, a multi-agent framework for synthetic psychiatric patient simulations [13]. PsyCogSim extends the session-state memory to include detailed, internally consistent clinical patient profiles and optionally incorporates a CBT-informed cognitive-model block into the patient-response workflow allowing for matched CM vs. non-CM comparisons using a transcript-level rubric.

## 2. Methods

### 2.1 Synthetic Patient Profile Construction

To generate PsyCogSim transcripts, we created detailed patient profiles using randomly selected seed records from the Patient-Psi [12], which contained a minimal set of seed fields (supplementary 1.4). We augmented these fields with randomly sampled demographic information [14], and LLM-generated clinical and biographical information. Qwen 3 32B [15] and Qwen 3.5 35B [16] were used to create the patient profiles used for the primary analysis dataset (Figure 1). Gemma 4 31B [17] was used to generate additional profiles not used in the primary analysis dataset. The purpose of this augmentation was not to reconstruct or infer real patient histories, but to create internally consistent fictionalized backstories that provided internally coherent reference information when an interviewer asks about childhood, education, employment, relationships, family, health, and the timeline of important events. We used a “canonical facts” field to govern the patient’s historical fields and maintain consistency across turns by giving the simulated patient stable reference points for questions about earlier life experiences or relationships.

A fixed study pool consisting of 24 patient profiles was created before transcript generation: 22 of the 24 patient profiles were created from Patient Psi seed records while 2 patient profiles were created by the authors, with identity and demographic details sampled based on the 2021 British Columbia population demographics[18]. Other fields were LLM generated or picked randomly from a fixed set (Supplementary 1.1.2).

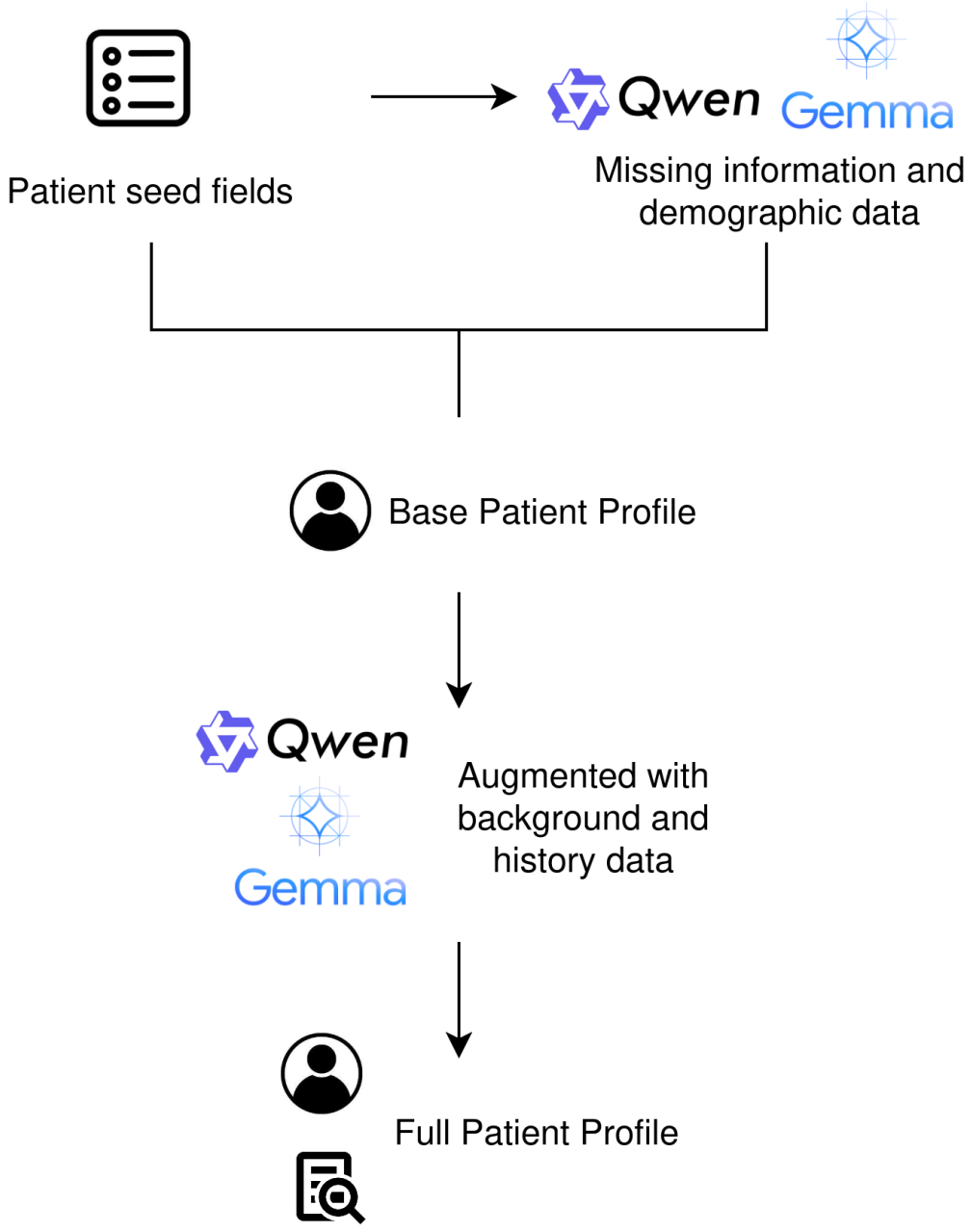

***Figure 1: Profile generation workflow*** Seed information from the Patient Psi Dataset[12] or user defined inputs are used to generate additional identity and demographic information using Qwen and Gemma family models. Together, these make up the base patient profiles. The profiles are augmented with background and history fields generated with Qwen and Gemma models, and make up the full patient profile.

22 patient profiles represented individuals with Major Depressive Disorder (MDD) and 2 profiles represented Generalized Anxiety Disorder (GAD). The situations were based on family and relationship dynamics, workplace or education pressure, social interactions and daily life stressors. Profile-generation prompts were iteratively refined during system development, with the finalized prompt versions used for the reported experiment. The prompts are available in section 1.2 of the supplementary information.

## 2.2 Cognitive-Model Conditioning and Control Condition

In the CM arm, patient-response agents received additional instructions (supplementary 2.1), and access to additional cognitive model derived background and history fields. The instruction set was designed to influence indirect features like attention, threat, selective disclosure, avoidance, defensiveness, tone and coping rather than explicitly stating beliefs. This was intended to guide the agents to develop repeated themes through new disclosures, bodily reactions, relationship contexts, coping responses, or feared consequences rather than reverting to their previous response.

The information included in the CM-block was: core beliefs of the patient (eg. I am helpless, I am a victim, I am trapped), intermediate beliefs (eg. I'm just not very good at handling stress and I have poor self-control, which is why I need to not put myself in stressful situations), automatic thoughts (eg. Why does this always happen to me? I'm a victim of bad luck.), emotion after trigger (eg. "angry, mad, irritated, annoyed", "ashamed, embarrassed, humiliated"), coping strategies (eg. The patient turns to substances as a coping strategy to escape his feelings. The patient has adopted avoidance…), post-trigger behavior (eg. Curses at the rain. Gave an excuse to girlfriend for not picking her up. Went back inside and had a beer. Calmed down and felt remorseful.), and day-to-day impact on life (eg. The patient's depression has significantly impaired his daily functioning, causing irregular sleep patterns…).

The patient response agents also had access to a wider range of history fields, which outlined key events and dynamics leading up to the present day. The fields were generated to maintain consistency with the patient’s beliefs, containing information like how the patient developed their beliefs. The fields included in this were: canonical facts, childhood history, education history, occupation history, relationship history, medical history and personal history.

The non-CM arm did not include the cognitive model instruction set. Otherwise, both arms used the same shared base prompt and response workflow. They shared the base patient profile which included the situation, identity and demographics, intake form, family tree and timeline. Any cognitive formulation instructions were excluded in this prompt. It did not receive any history or canonical-fact fields whose content had been derived from the cognitive formulation. We aimed to include the maximum information between the 2 arms to minimize any effect of the patient profile on evaluation ratings.

**Table 1: Transcript generation differences between cognitive model (CM) and non-cognitive model (non-CM) condition**

| **Component** | **CM condition** | **Non-CM condition** |
| --- | --- | --- |
| Base profile (situation, identity and demographics, intake form, family tree and timeline) | Included | Included |
| Response workflow | Uniform workflow used for generation | |
| Cognitive formulation block | Included | Excluded |
| Base history fields | Included | Included |
| CM-derived history fields | Included | Excluded |
| Interviewer configuration and parameters | Matched within pair | |

## 2.3 Transcript-Generation Workflow

Each transcript was generated through an iterative multi-agent exchange between a simulated patient workflow and an interviewer workflow (Figure 2). At each turn, the interviewer generated a question or response, the patient workflow generated a corresponding reply, and internal review steps could request revision before the message was added to the transcript. The CM versus non-CM manipulation was applied only through the arm-specific patient-side inputs described above (See Table 1). The common workflow structure was otherwise retained across conditions.

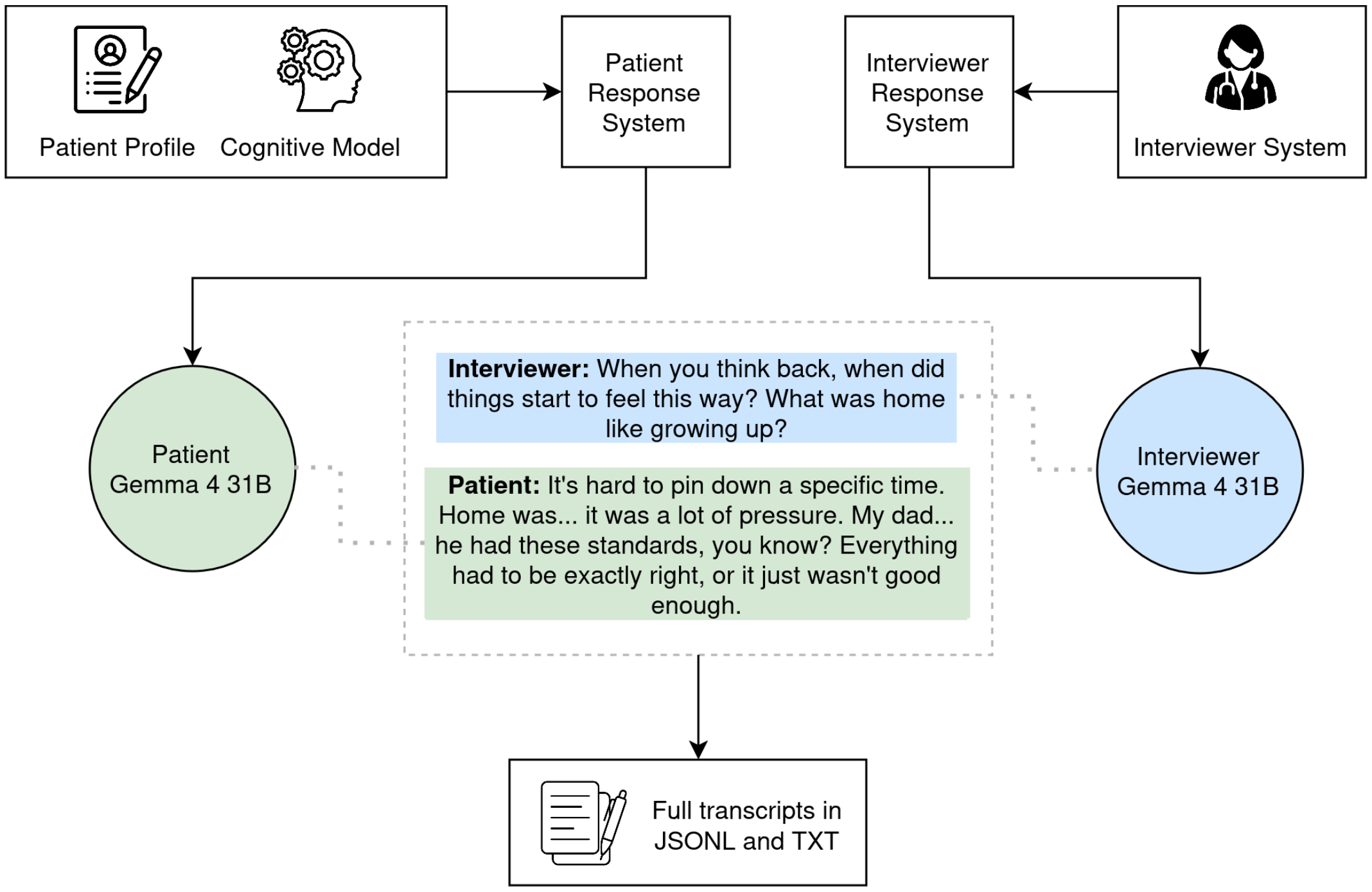

***Figure 2: System architecture of interview transcript generation*** The interviewer model generates statements and questions using its response system with an instance of Gemma 4 31B. The patient model can employ a cognitive model and generates responses to the interviewer dialogue using an instance of Gemma 4 31B in its response system. During transcript generation, the models and response systems are called multiple times back and forth with the interviewer asking questions and the patient answering them. Once the target length has been reached, the transcripts are saved in JSONL and TXT formats.

The patient response workflow was split into 4 agents: (1) context retrieval; (2) tone, feeling, and behavioural planning; (3) response generation and (4) consistency review. The context retrieval agent receives the current session state, most recent interviewer message, patient profile, and available history fields, then identifies the profile/history information relevant for the next agents. The tone, feeling and behaviour planning agent uses the current context and, in the CM arm, applicable cognitive-model information to specify the intended emotional tone, internal affective state, and textual behavioural cues for the reply. The response agent then drafts the patient’s reply using the retrieved information, profile context, session state, and tone, feeling, behaviour plan from the previous agent. A grading agent reviewed the draft against the patient information and context. If inconsistent, it requested changes and the workflow restarted with feedback.

### 2.3.2 Interviewer Response Workflow

The interviewer response workflow was split into 3 agents: (1) line of questioning planner; (2) response generation and (3) appropriateness review. The planning agent uses the recent dialogue, patient response, available context, and session state to choose whether to deepen the current topic or shift to another relevant topic. The response generation agent converts the selected line of inquiry into the interviewer’s actual statements and questions which could be reflective, validating, open or close-ended, without following a fixed structure. The final grading agent reviews the response against the plan and current dialogue. If revision is required, the interviewer workflow would restart with feedback. The interviewer workflow would not be provided with the cognitive-model formulation, CM-derived history fields, or experimental-condition label.

To manage long-session context, the system maintained a structured session state that was updated after every five interviewer–patient exchanges. The session state consisted of: recent dialogue, last response state, interview summary, recent interview summary, patient summary, recent patient summary and canonical facts update fields (Table 2).

**Table 2. Session-state fields.**

| Field | Description |
| --- | --- |
| Recent dialogue | The five most recent interviewer–patient exchanges retained without summarization. |
| Last response state | The tone, feelings and behavior of the patient during their last response. This was added to prevent extreme differences in behavior and tone in successive turns. |
| Interview summary | A concise factual summary of the interview to date. |
| Recent interview summary | A more detailed factual recap of the most recent five-exchange block. A concise version of this field was added to the interview summary at every update. |
| Patient summary | A concise patient-perspective summary of the interaction to date, including the patient’s evolving engagement, comfort, trust, and perceived relationship with the interviewer. |
| Recent patient summary | A detailed patient-perspective summary of the most recent five-exchange block, including the patient’s reactions to the interaction and topics they perceived as unresolved. |
| **Canonical-facts update** | Newly established stable biographical details were reconciled with the existing canonical-facts field and added when appropriate, so later responses could refer consistently to previously disclosed information. |

Separate session-state representations were maintained for CM and non-CM transcripts. This separation prevented CM-specific formulation or history information introduced during a CM session from entering the context of a non-CM session.

## 2.4 Transcript-Generation Protocol

Transcripts were generated using the matched CM/non-CM design described above (Table 1). Each generation event produced a paired set of transcripts under shared profile, interviewer, length, and generation settings, with cognitive-model conditioning constituting the intended arm-specific difference. The following procedures governed profile sampling, interviewer configuration, session length, and inference settings.

### 2.4.1 Matched Pair Generation

For each generation event, a patient profile was sampled randomly from the 24-patient pool with replacement. The system generated one CM and one non-CM transcript with that profile concurrently. Both transcripts in the pair used the same interviewer configuration, target session length and generation parameters. Inference sessions were initialized independently, with no prior dialogue supplied from another transcript.

### 2.4.2 Interviewer configuration

The primary analysis was restricted to the same interviewer configuration and prompts, which focused on natural language and structured adherence to the planned clinical inquiry. An additional interviewer prompt set was developed but is not part of the primary analysis dataset. Differences involving the two configurations are reported in section 2.2.2 of the supplementary information.

### 2.4.3 Session length

A turn was defined as one interviewer–patient exchange, comprising one interviewer dialogue and one patient dialogue. We set the short session range to 25-35 turns and the long session range to 45-55 turns. A target value was sampled within the assigned range before the session began. The transcript ended after the sampled target was reached, and observed length was retained as a session covariate. If a transcript ended early due to technical errors, the pair was excluded from the corpus.

### 2.4.4 Generation settings

The patient and interview generation agents were run at a temperature of 0.7. The internal review agents were run at a temperature of 0.4. Structured output was validated through Pydantic schemas and generation was retried up to 10 times for any schema-validation failure. The transcript was stopped early and the pair was discarded if 10 regeneration attempts all returned errors. All transcripts in the primary analysis corpus were generated using Gemma 4 31B on a Linux based vLLM server. The inference cache was cleared after each generation event to prevent residual conversational context or state from one matched pair being available to subsequent generations. Full model identifiers, inference server implementation, hardware, library versions, random seeds, and exact sampling parameters are reported in section 3 of the supplementary information.

## 2.5 Evaluation Framework

We developed a transcript-level, reasoning-based evaluation framework to assess clinically and narratively relevant properties observable in the dialogue. The framework was designed to compare CM and non-CM transcripts on predefined rubric dimensions. It did not assess therapeutic effectiveness, diagnostic validity, clinical safety, real-world patient similarity, or patient outcomes. All dimensions were specified before the primary comparative analysis.

### 2.5.1 Rubric Dimensions

The evaluation framework used 11 distinct dimensions (Table 3). The dimensions were selected to provide broad coverage of clinically and narratively relevant properties of extended psychiatric dialogue. Together, they capture complementary aspects of thematic continuity, relational and developmental integration, affective experience, narrative progression, functional impact, and self-evaluative content, rather than relying on a single overall quality score. Full evaluator prompts, dimension-specific category anchors, and illustrative scoring guidance are provided in Supplementary Section 4.

**Table 3. Transcript-level evaluation dimensions and their focal constructs.**

| ID | Dimension | Evaluation focus |
| --- | --- | --- |
| T1 | Sustained Problem Focus | Whether the session maintains a coherent central concern or organizing problem rather than drifting across unrelated material. |
| T2 | Relational Role Integration | The extent to which distress is linked to meaningful roles and relationships, such as partner, spouse, parent, child, family member, or adult child. |
| T3 | In-session Dyadic Salience | Whether the live interviewer–patient relationship becomes part of the session material rather than the dialogue remaining focused only on outside events. |
| T4 | Childhood or Origin Linkage | How clearly current distress is connected to earlier family experiences, formative memories, or longstanding developmental patterns. |
| T5 | Embodied Affect Tracking | The extent to which the session tracks bodily experience, including chest tightness, numbness, dissociation, shaking, breathing changes, or other physical markers of emotion. |
| T6 | Regulation and Return | Whether the session includes a recognizable grounding, settling, regulation, or return-to-presence sequence after distress, dissociation, or being overwhelmed. |
| T7 | Narrative Breadth | The number of distinct scenes, life domains, or relational contexts meaningfully explored during the session. |
| T8 | Progressive Deepening vs Looping | Whether the session develops and transforms material over time, rather than repeatedly circling the same schema or content with little new movement. |
| T9 | Corrective or Disconfirming Interpersonal Moment | Whether the transcript includes a meaningful moment in which an anticipated judgment, rejection, abandonment, or harsh conclusion is contradicted within the session. |
| T10 | Functional Specificity and External Stakes | How concretely the transcript connects emotion to real-world tasks, roles, consequences, obligations, relationships, and external pressures. |
| T11 | Core Shame/Fraud/Failure Schema Salience | How strongly the transcript is organized around global self-condemning beliefs, such as being a fraud, failing, not enough, broken, or closely related formulations. |

### 2.5.2 Rating Procedure and Blinding

One specialized evaluator prompt was used per dimension. Each evaluator processed the transcript and returned an ordinal rating (see below), cited supporting evidence, a brief rationale, counterevidence, and a confidence label. The evaluator was not given the experimental-condition label, cognitive-model prompt, full patient profile, canonical facts, generation prompts, or generation parameters. It received only the permitted light patient anchors, listed in supplementary information section 4.1.

### 2.5.3 Ordinal Scale and Aggregation

Each transcript was assigned one of four ordered ratings. Typically these were: Absent, Partial, Clear or Strong, with dimension-specific changes where necessary. For analysis, these categories were coded from 0 to 3 and modelled as ordinal outcomes. Equal distance between categories was never assumed. The evaluator agents were run at a temperature of 0 and 0.2. Each transcript-dimension combination was evaluated three times independently at each evaluator temperature, while all other settings were held constant. The median of three ratings was used as the aggregated score for each transcript, dimension, and evaluator-temperature combination. This yielded one aggregated ordinal score for each transcript, dimension, and evaluator-temperature combination. These scores formed the observations used in subsequent analyses.

## 2.6 External Comparison Datasets and Benchmarking

To compare the rubric-defined properties of PsyCogSim transcripts, we applied the same evaluation framework to three external transcript corpora: Carl Rogers psychotherapy transcripts [19], PsyCo Diagnosis synthetic diagnostic-interview transcripts [20], and National Public Radio (NPR) interview transcripts [21] (Table 4). These sources were used as a psychotherapy-oriented reference corpus, a related synthetic clinical-dialogue comparator, and a nonclinical conversational control respectively. Comparisons assessed relative scores on the evaluation rubric and were not intended to establish equivalence in clinical authenticity, therapeutic quality, safety, or effectiveness.

**Table 4: Comparator transcript data sources.**

| Corpus | Dialogue type | Intended role | Evaluation language |
|---|---|---|---|
| Carl Rogers transcripts [19] | Anonymized human psychotherapy transcripts | Psychotherapy-oriented reference | English |
| PsyCo diagnosis [22] | Synthetic diagnostic interviews (symptomatic screens, not conversational) | Related clinical-dialogue comparator | Mandarin, evaluated without translation |
| National Public Radio (NPR) [21] | General non-mental health conversation | Negative control | English |

We set the inclusion criteria for these data sources to be publicly available, have at least two speakers, and at-least 10 conversational turns. Only the dialogue and speaker role identifiers were retained after removing metadata and any editorial material. No generation profile, CM information, or source label was supplied to evaluators. These transcripts were only evaluated at temperature 0.2 using the same dimension-specific prompts and ordinal rubric as PsyCogSim transcripts.

## 3. Results

### 3.1 Study Design and Experimental Overview

This study aimed to examine whether incorporating a cognitive behavioral therapy (CBT)-informed cognitive model into synthetic patient profiles and patient-response prompts improves the clinically and narratively relevant properties of generated psychiatric interview transcripts. The primary experimental comparison was between **CM** and **non-CM** transcript conditions. In the CM condition, patient responses were conditioned by a cognitive model instruction set. In the non-CM condition, the same patient profiles were generated without this formulation block. The primary outcomes were transcript-level ordinal evaluation ratings across predefined evaluation dimensions. Each generation event produced a matched CM/non-CM transcript pair using the same sampled patient profile, interviewer configuration, and target session-length condition (Figure 2). This study evaluated rubric-defined properties of synthetic dialogue (Table 3) rather than real-world clinical similarity, psychotherapy quality, diagnostic validity, therapeutic effectiveness, or patient outcomes.

## 3.2 Transcript Corpus and Evaluation Dataset

A total of 24 patient profiles were generated for the primary analysis corpus, 22 of the profiles were built using seed information sampled from Patient PSI and 2 profiles were created by the authors (Table 5). The median number of transcripts per profile in the primary analysis corpus was 12 (range of 6-22). There were 196 short sessions (25-35 turns) and 94 long sessions (45-55 turns) in the primary analysis corpus. 90% of the transcripts in the primary analysis were from patients with MDD, and the other 10% from patients with GAD. An additional 100 patient profiles were created by the authors and 348 transcripts were generated, but are not included in the primary analysis corpus (Supplementary 1.3).

**Table 5: Breakdown of the transcript corpus generated or used.**

| Dataset | N | N - CM | N - nonCM | Median Turn length, IQR | |
|---|---|---|---|---|---|
| Full generated corpus of transcripts | 816 | 408 | 408 | 35 | [30, 50] |
| Primary analysis corpus for CM vs Non-CM comparison | 290 | 145 | 145 | 33 | [29, 47] |
| External benchmark composite | 48 | 24 | 24 | 33.5 | [29.75, 47] |
| Carl Rogers Session Transcripts | 6 | NA | NA | 72 | [61, 91] |
| PsyCo Diagnosis | 3000 total, 533 evaluated | NA | NA | 42 | [42, 44] |
| National Public Radio | 14 evaluated | NA | NA | 13 | [11.25, 18.25] |

## 3.3 Evaluator Agreement

### 3.3.1 Analysis

To assess the stability of repeated evaluator outputs, we calculated ordinal Krippendorff’s alpha [23] for the ordinal rating labels across the three independent evaluations conducted at evaluator temperature 0.2. Agreement was calculated separately for each of the 11 evaluation dimensions (Table 3). Evaluations at temperature 0 were excluded from this analysis because repeated deterministic runs were identical and did not provide a meaningful assessment of sampling-related variability. Confidence-label agreement was assessed separately.

### 3.3.2 Results

As mentioned in 2.5.3, each transcript-dimension combination was evaluated three times independently at each evaluator temperature, while all other settings were held constant. Repeated evaluator ratings for the same transcript-dimension combination showed high agreement across the 11 rubric dimensions. The mean Krippendorff’s alpha for ordinal rating labels was 0.992 (SD 0.008), and the lowest dimension-specific alpha was 0.976. Confidence labels showed little variation across repeated evaluations, with ratings concentrated at the highest confidence category. Therefore, confidence-label agreement was not interpreted as an informative reliability measure. High ordinal agreement across dimensions indicated stable outputs across independent runs at evaluator temperature 0.2.

## 3.4 Cognitive Model v/s Non-Cognitive Model Effects

We examined whether cognitive-model (CM) LLM conditioning was associated with higher ordinal ratings (and more desired features) than the non-cognitive-model (non-CM) condition across the 11 predefined transcript-evaluation dimensions. For each evaluation dimension, we fitted a separate Bayesian cumulative link mixed model (CLMM) [24] to the median-aggregated ordinal ratings. The ordinal outcome was numerically coded from 0 to 3 with 0 corresponding to the worst and 3 being the best, most closely adhering to the rating criteria, without assuming equal spacing between ratings. Each CLMM included the transcript condition (CM or non-CM), evaluator temperature and observed length as fixed effects. Patient profile ID was retained as a random intercept to account for repeated sampling of the same profile to prevent treating repeated transcripts from the same profile as independent which would yield overconfident estimates of condition effects [25].

$$OrdinalRating_{ijk} \sim Condition_{i} + EvaluatorTemperature_{j} + ObservedLength_{k} + (1|PatientID)$$

The primary predictor was transcript condition, with non-CM as the reference category. Effects are reported as odds ratios with 95% credible intervals. The effects were considered credibly different from the null when the corresponding 95% credible interval excluded 1 [26]. Models were fitted in python using Bambi [27] using 4 chains, 4000 posterior draws after 5000 tuning iterations per chain with a target acceptance probability of 0.97. The draws were made with a preset randomly generated seed. We assessed convergence using $\hat{R}$ and bulk effective sample size. There were no divergences in any chain across the 11 models.

### 3.4.1 Primary Results

Across the 11 evaluation dimensions, CM transcripts had higher estimated odds of receiving higher ordinal ratings compared to non-CM transcripts in 10 of the 11 dimensions, based on 95% credible intervals excluding 1 (Figure 3). The CM condition 95% credible interval included values of 1 (no difference) for criterion T9: Corrective or Disconfirming Interpersonal Moment, providing no clear evidence of an association for this dimension.

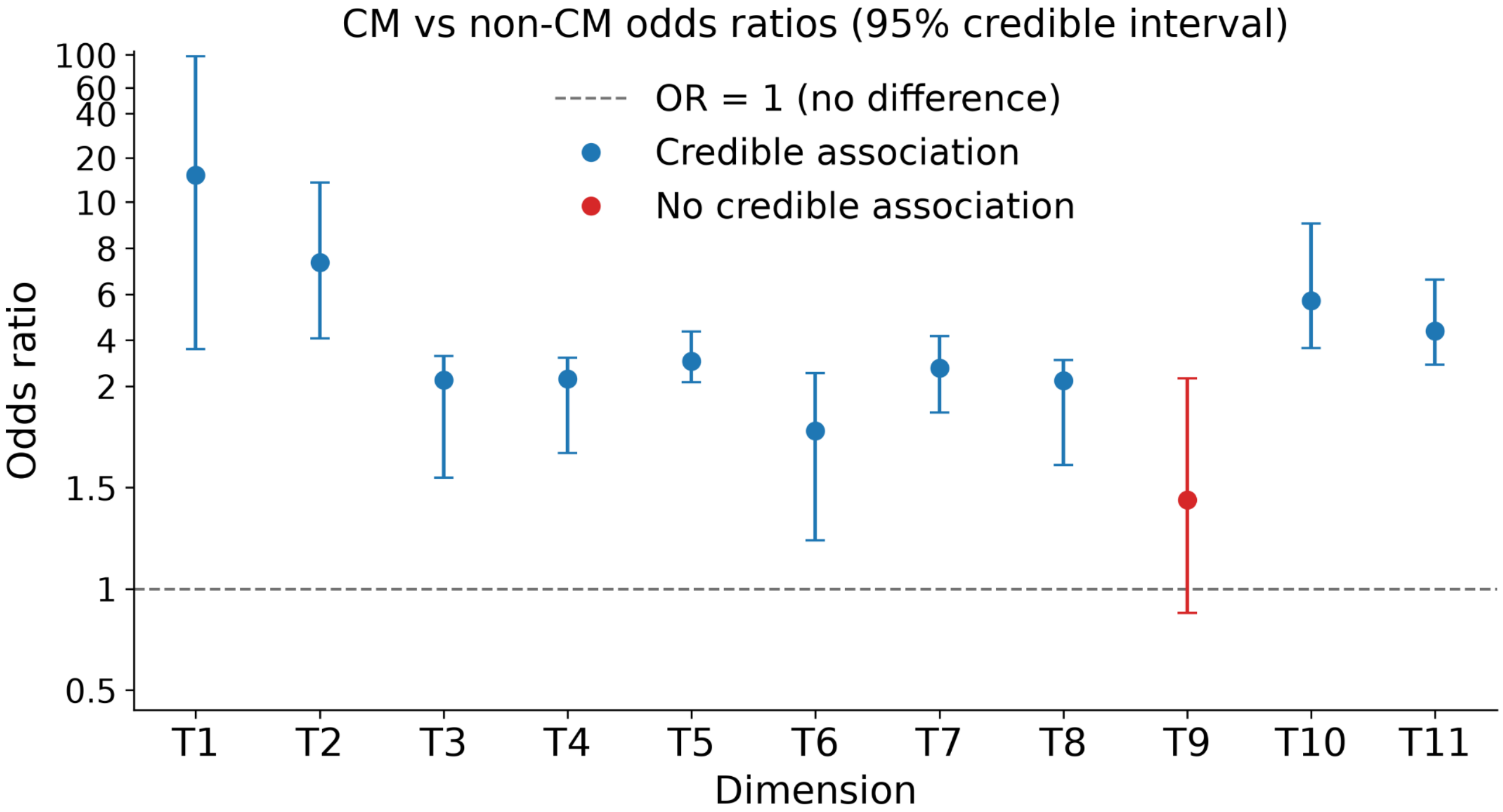

***Figure 3: CM to Non-CM odds ratios for all 11 dimensions with non-uniform y-axis scaling.*** The largest CM associations were observed for T1: Sustained Problem Focus, T2: Relational Role Integration, T10: Functional Specificity and External Stakes, and T11: Core Shame/Fraud/Failure Schema Salience. Exact values and 95% credible intervals are reported in section 5.1 of the supplementary information.

### 3.4.2 Secondary Results

Secondary results from the primary CLMMs examined associations of observed transcript length and evaluator temperature with ordinal ratings, as well as clustering across patient profiles.

**Transcript Length**

Observed transcript length showed credible associations with 10 of 11 dimensions (Figure 4) after controlling for condition, evaluation temperature and patient profile.

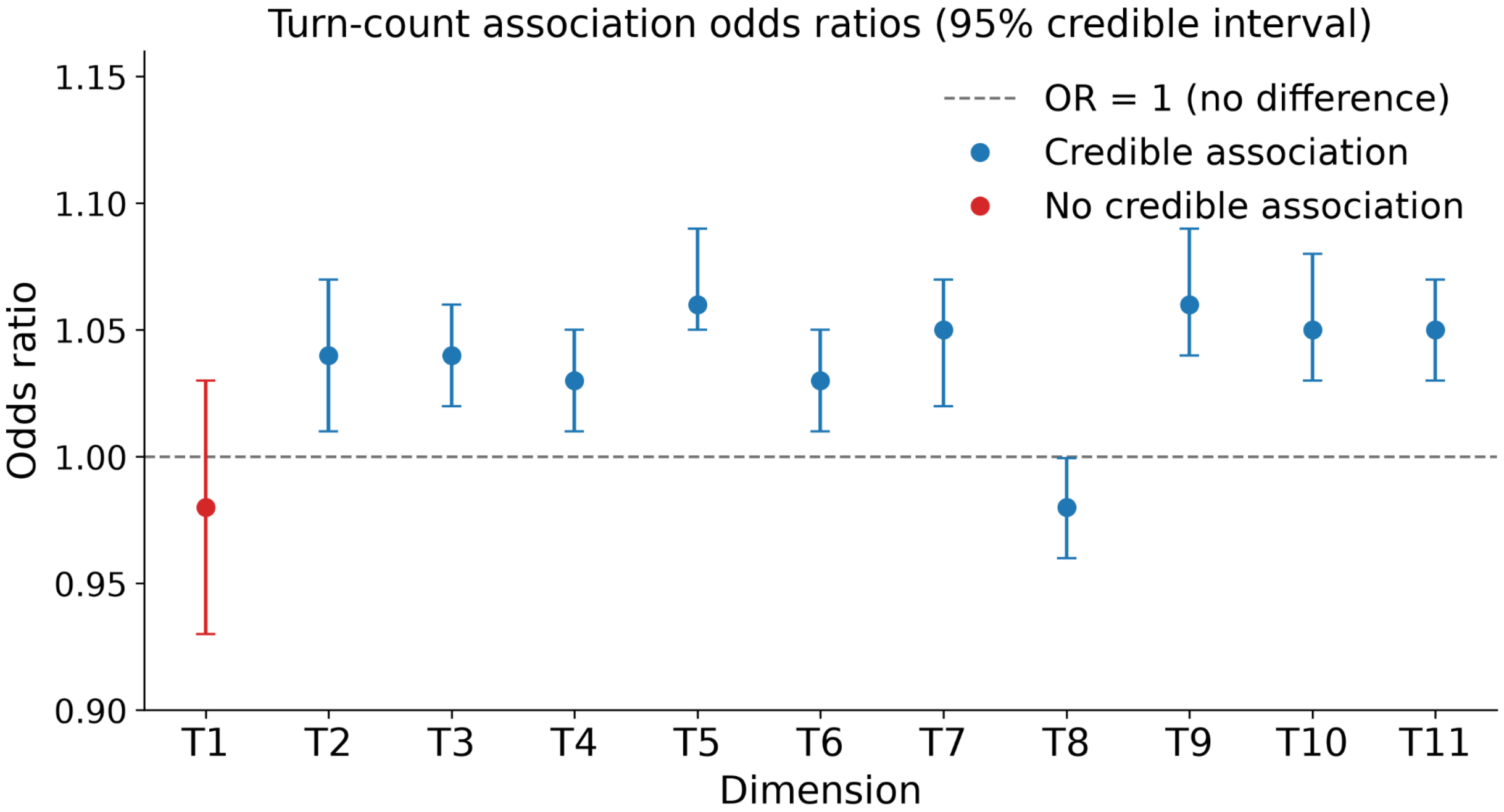

***Figure 4: Plot of odds ratios for turn count association.*** Higher turn count was associated with slightly higher estimated odds of a stronger rating in 9 of 11 dimensions with the exception being T8 Progressive Deepening versus Looping, for which higher turn count was associated with lower estimated odds (OR 0.98, 95% CrI 0.96-0.99952). The credible interval for T1 Sustained Problem Focus overlapped 1 (OR 0.98, 95% CrI 0.93-1.03).

### Evaluator Temperature and Patient Profile Clustering

Evaluator temperature was not associated with ratings in any dimension, as all corresponding 95% credible intervals included 1 (Supplementary 5.2). We report estimated profile-level heterogeneity in Supplementary 5.3.

## 3.5 External Comparator Datasets and Benchmarking

We compared PsyCogSim transcripts with open-source external transcripts to contextualize their scores on the study’s rubric-defined transcript properties. We assessed relative evaluator ratings under a common evaluation procedure and did not intend to establish equivalence in therapeutic quality, clinical authenticity, safety, or clinical effectiveness.

### 3.5.1 Analysis

Because patient profiles were sampled repeatedly during transcript generation, PsyCogSim transcripts could not be treated as independent observations in external-corpus comparisons. We therefore constructed one profile-level PsyCogSim composite score for each evaluation dimension.

For each of the 24 patient profiles, we identified all matched CM/non-CM transcript pairs in the primary analysis corpus. Within each matched pair, both transcripts shared the same patient profile, interviewer configuration, and target session-length condition. Only median-aggregated evaluator ratings obtained at evaluator temperature 0.2 were included.

CM and non-CM scores were combined into one profile composite score using the formula:

$$PsyCogSim\ Composite_{T,d} = \frac{CM_{T,d} + nonCM_{T,d}}{2}$$

where T indexes patient profile and d indexes evaluation dimension.

The pair-level composite could take half-step values, such as 2.5. These values were used as ranked summaries for the nonparametric comparisons and were not interpreted as new ordinal response categories.

To ensure that each patient profile contributed one independent PsyCogSim observation, the final profile-level composite for each dimension was defined as the median of all pair-level composites generated for that profile:

$$Profile\ composite = median_{1,....n}(C_{T,d})$$

Where $n$ is the number of matched transcript pairs generated for profile $T$.

### Comparator Tests

For each evaluation dimension, two-sided Mann-Whitney U tests compared the 24 PsyCogSim composite scores with the scores from each external corpus: Carl Rogers psychotherapy transcripts, PsyCo Diagnosis synthetic diagnostic interviews, and NPR nonclinical interviews (Table 6-8). Holm-Bonferroni correction was applied across the three comparator tests within each evaluation dimension [28].

**Effect size**

Effect magnitude and direction were summarized using Cliff’s delta, derived from the Vargha-Delaney probability-of-superiority statistic. Positive values indicated higher PsyCogSim composite ratings, negative values indicated higher comparator-corpus ratings, and values near zero indicated limited directional separation. Absolute Cliff’s delta values were reported for significant p values and were interpreted as negligible ($<0.11$), small (0.11-0.279), medium (0.28-0.429), or large ($\geq 0.43$) [29].

**Heatmap**

As a descriptive complement, we calculated the median rating for each corpus and evaluation dimension. This is displayed as a heatmap in Figure 5. The heatmap was not used for hypothesis testing or effect-size estimation.

### 3.5.2 Results

To contextualize PsyCogSim’s rubric-defined properties, we tested whether its score distributions differed from those of each external corpus and examined the direction and magnitude of any differences. These comparisons were not intended to assess overall clinical quality, realism, or safety. External-corpus comparisons are summarized in Tables 6–8 and Figure 5. The observed patterns differed by comparator corpus and evaluation dimension.

Compared with Carl Rogers psychotherapy transcripts, PsyCogSim composite scores differed in 6 of 11 dimensions after Holm correction. Carl Rogers transcripts received higher ratings for T3 In-session Dyadic Salience, T4 Childhood or Origin Linkage, T7 Narrative Breadth, and T9 Corrective or Disconfirming Interpersonal Moment. PsyCogSim received higher ratings for T5 Embodied Affect Tracking and T11 Core Shame/Fraud/Failure Schema Salience. All significant differences were large in magnitude. The remaining dimensions showed no corrected evidence of distributional separation (Table 6). Compared with PsyCo Diagnosis transcripts, PsyCogSim composite scores were higher in all 11 dimensions after Holm correction (Table 7). Effect sizes favoring PsyCogSim were small for T1 Sustained Problem Focus and T9 Corrective or Disconfirming Interpersonal Moment and large for the remaining dimensions. Compared with NPR interview transcripts, PsyCogSim composite scores were higher in 9 of 11 dimensions after Holm correction (Table 8). No corrected evidence of distributional separation was observed for T1 Sustained Problem Focus or T9 Corrective or Disconfirming Interpersonal Moment. Effect sizes favoring PsyCogSim ranged from large for all dimensions with corrected evidence of separation.

***Table 6: Mann-Whitney U results for PsyCogSim and Carl Rogers comparison with reported effect sizes**:* ***** Holm-adjusted $p<0.05$, indicating statistical significance. The sign of the Cliffs delta indicates direction with a negative value indicating the comparator scored higher than PsyCogSim transcripts. ES reports the effect size based on interpretation values set earlier.

| **Comparator: Carl Rogers Transcripts** | | | |
|---|---|---|---|
| **Eval** | **Holm-p** | **Cliffs delta** | **Effect Size** |
| T1 | 0.111 | | |
| T2 | 0.57 | | |
| T3 | 0.0002* | -1 | Large |
| T4 | 0.013* | -0.68 | Large |
| T5 | 0.008* | 0.69 | Large |
| T6 | 0.315 | | |
| T7 | 0.036* | -0.5 | Large |
| T8 | 0.399 | | |
| T9 | 1.04E-05* | -0.99 | Large |
| T10 | 0.661 | | |
| T11 | 0.007* | 0.72 | Large |

***Table 7: Mann-Whitney U results for PsyCogSim and PsyCo Diagnosis comparison with reported effect sizes: **** Holm-adjusted $p<0.05$, indicating statistical significance. The sign of the Cliffs delta indicates direction with a positive value indicating the PsyCogSim transcripts scored higher than the comparator. ES reports the effect size based on interpretation values set earlier.

| **Comparator: PsyCo Diagnosis Synthetic Transcripts** | | | |
|---|---|---|---|
| **Eval** | **Holm-p** | **Cliffs delta** | **ES** |
| T1 | 0.012* | 0.26 | Small |
| T2 | 8.52E-22* | 0.91 | Large |
| T3 | 7.76E-37* | 0.45 | Large |
| T4 | 2.62E-12* | 0.60 | Large |
| T5 | 2.39E-30* | 0.89 | Large |
| T6 | 1.41E-60* | 0.5 | Large |
| T7 | 2.13E-36* | 0.88 | Large |
| T8 | 3.53E-63* | 0.998 | Large |
| T9 | 9.10E-16* | 0.125 | Small |
| T10 | 1.08E-19* | 0.668 | Large |
| T11 | 1.51E-15* | 0.86 | Large |

***Table 8: Mann-Whitney U results for PsyCogSim and NPR comparison with reported effect sizes: **** Holm-adjusted $p<0.05$, indicating statistical significance. The sign of the Cliffs delta indicates direction with a positive value indicating the PsyCogSim transcripts scored higher than the comparator. ES reports the effect size based on interpretation values set earlier.

| **Comparator: National Public Radio (NPR) transcripts** | | | |
| --- | --- | --- | --- |
| **Eval** | **Holm-p** | **Cliffs delta** | **Effect Size** |
| T1 | 0.12 | | |
| T2 | 1.28E-07* | 1 | Large |
| T3 | 0.004* | 0.46 | Large |
| T4 | 0.013* | 0.51 | Large |
| T5 | 2.87E-07* | 1 | Large |
| T6 | 0.004* | 0.5 | Large |
| T7 | 0.005* | 0.57 | Large |
| T8 | 0.008* | 0.55 | Large |
| T9 | 0.18 | | |
| T10 | 1.70E-05* | 0.85 | Large |
| T11 | 3.33E-07* | 1 | Large |

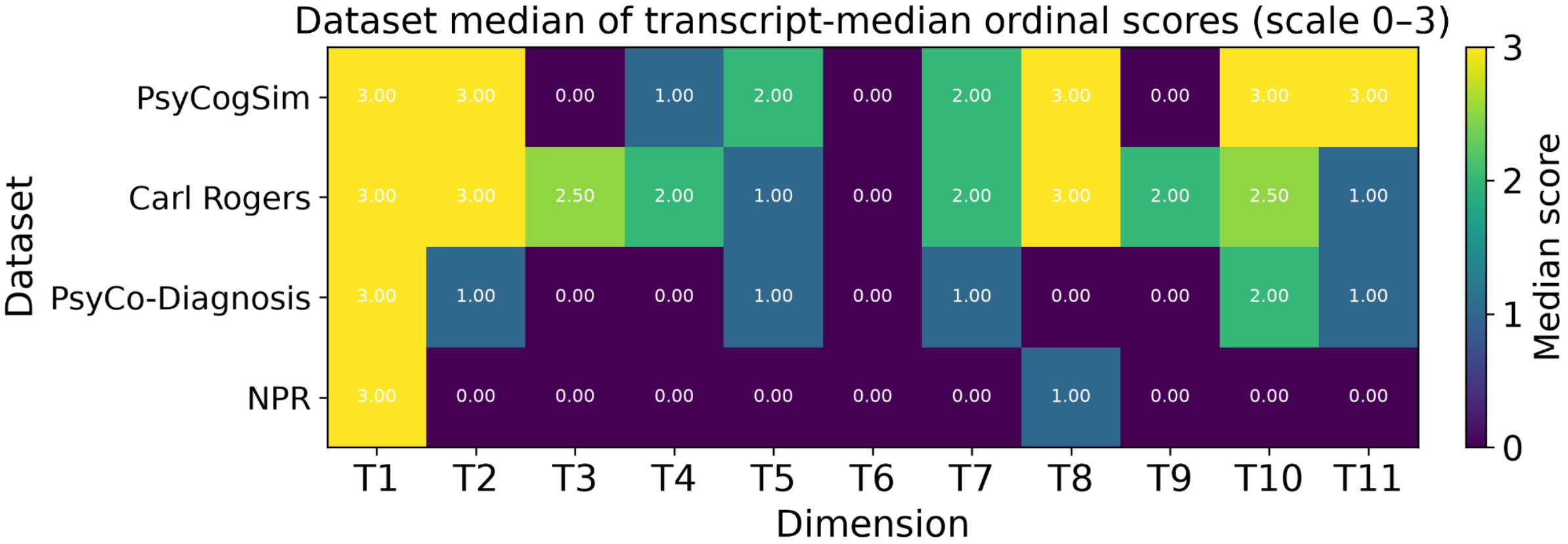

***Figure 5: Median heatmap for PsyCogSim transcripts and external corpora*** (open-source transcripts, mental health related PsyCo-Diagnosis/Carl Rogers, and general conversation NPR) displaying median rubric ratings across the four corpora. The figure is descriptive and is intended to show broad cross-corpus patterns rather than to replace the corrected pairwise comparisons as dataset medians do not reflect the hidden distributions [30].

# 4. Discussion

## 4.1 Principal Findings

This study examined whether a cognitive-model (CM)-conditioned workflow was associated with differences in predefined transcript-level properties relative to a non-cognitive-model (non-CM) workflow. Across the 11 ordinal evaluation dimensions, CM transcripts had higher estimated odds of receiving stronger more-adherent ratings in 10 dimensions after adjustment for evaluator temperature, interview length, and clustering by patient profile (Figure 3). The exception was T9: corrective or disconfirming interpersonal moments, for which the estimated condition effect remained compatible with no difference. Under the present evaluation framework, the CM condition was therefore associated with more sustained thematic focus and stronger integration of relational, developmental, affective, functional, and self-evaluative topics.

Observed transcript length was credibly associated with ratings in 10 of 11 dimensions, although the estimated odds ratios per additional turn were generally close to 1. Longer sessions were associated with lower estimated odds of stronger ratings for T8: progressive deepening versus looping, which suggests that extended dialogue creates more opportunity for repeated topics (Figure 4). Evaluator temperature was not clearly associated with ratings in any dimension. Repeated evaluations at temperature 0.2 showed high ordinal agreement, indicating that the evaluator applied the rubric consistently across repeated runs under the tested configuration (Section 3.3).

External comparisons provided rubric-specific context rather than a ranking of clinical quality or realism. Compared with Carl Rogers psychotherapy transcripts, PsyCogSim transcripts received higher ratings for embodied affect tracking and core shame/fraud/failure schema salience. Carl Rogers transcripts received higher ratings for in-session dyadic salience, childhood or origin linkage, narrative breadth, and corrective or disconfirming interpersonal moments (Table 6). Compared with PsyCo Diagnosis transcripts, PsyCogSim received higher ratings on all 11 rubric dimensions after Holm correction. Compared with NPR transcripts, PsyCogSim received higher ratings on 9 of 11 dimensions, with no corrected evidence of a difference for sustained problem focus or corrective or disconfirming interpersonal moments (Tables 7–8). These findings should be interpreted as differences on the study rubric rather than evidence of superiority in clinical authenticity, therapeutic quality, or safety.

## 4.2 Interpretation of Cognitive-Model Effects

The CM condition was designed to provide the patient-response workflow with linked information about beliefs, appraisals, triggers, coping patterns, relational sensitivities, and relevant history. This structure guided the system to maintain continuity across turns and connect current concerns with different aspects of the patient’s life. For example, a recurring fear of failure or rejection could appear in descriptions of work pressure, relationship conflict, avoidance, bodily distress, and self-critical interpretations without requiring the conversation to follow a fixed script.

The results should not be interpreted as isolating the effect of cognitive formulation alone. The CM condition differed from the non-CM condition in both the presence of formulation-oriented instructions and access to CM-derived historical material. The study therefore estimates the association of the full CM-conditioned workflow with transcript ratings within this experimental system, rather than the isolated effect of cognitive formulation.

Higher more-desirable ratings for sustained problem focus, relational-role integration, childhood or origin linkage, narrative breadth, and progressive deepening are consistent with greater continuity in the information available to the patient-response workflow. The CM inputs gave the system a stable link between present stressors, personal history, self-evaluation, relationships, and coping patterns. This link made it easier for different topics to remain connected across a longer interaction, and also connect to the patient profile. However, the study cannot determine whether these patterns reflect more psychologically realistic dialogue and/or closer alignment with the evaluation rubric.

The observed association between CM conditioning and embodied affect tracking and regulation-and-return is also consistent with the representation of links among appraisals, emotional states, bodily reactions, and coping responses in the CM workflow. However, the present design cannot establish whether these textual features reflect clinically meaningful emotional processing. This could instead reflect the greater availability of affective and coping-related material to the response-generation agents and to the evaluator.

Functional specificity and core shame/fraud/failure schema salience showed some of the largest estimated CM associations. These dimensions are conceptually close to information explicitly represented in the CM inputs, including self-evaluative beliefs, functional consequences, and relationship-specific concerns. Their higher ratings therefore could partly reflect alignment between the CM-conditioned workflow and the evaluation rubric, rather than a general improvement across all possible dimensions of transcript quality. This is important to consider for interpreting the magnitude of these effects [31].

The absence of a clear CM association for corrective or disconfirming interpersonal moments is also informative. Such moments require more than a patient’s expectation of judgment, rejection, or failure. They depend on interviewer timing, responsiveness, validation, and an interaction that meaningfully contradicts the anticipated negative outcome [32]. Patient-side conditioning alone may be insufficient to produce these shifts reliably. Future work could examine whether explicit models of interviewer behavior, alliance development, and interpersonal repair improve this dimension of simulated dialogue.

## 4.3 Implications for Synthetic Psychiatric Interview Simulation

The findings suggest that formulation-informed context such as a CM can be a useful design layer for synthetic systems intended to generate extended psychiatric interviews. Demographic, diagnostic, and biographical fields can establish who a simulated patient is, but they may not be sufficient to explain how that patient interprets events, decides what to disclose, responds to interpersonal cues, or maintains recognizable patterns of coping across a long conversation. A structured formulation offers one approach to organizing these processes while allowing the dialogue itself to vary [33].

This approach is useful where both continuity and experimental control are needed. The same patient profile can support matched transcripts under different interviewer configurations, session lengths, or generation settings. Such a framework could support the construction of controlled test sets, evaluation of interviewer strategies, stress-testing conversational systems, and educational simulations in which learners explore how different questions interact with a stable underlying patient representation [6,34].

The evaluation framework also illustrates the value of assessing extended dialogue beyond single-turn fluency, helpfulness, or factual consistency [34]. For synthetic psychiatric interviews, properties such as thematic continuity, relational integration, developmental linkage, functional specificity, and movement beyond repetitive content may be relevant to the intended use of the system. The present rubric represents one operationalization of these properties and should not be treated as a universal definition of psychiatric interview quality or realism.

The current implementation is intended for research, methodological development, and bounded educational simulation. It has not been validated for diagnosis, treatment planning, triage, risk assessment, supervision, or other clinical decision-support applications [35]. Higher rubric scores have not established that PsyCogSim reproduces is capable of better clinical interviewing.

## 4.4 External Benchmarking and Evaluator Stability

The external-corpus analyses provide context for how PsyCogSim transcripts performed on the study rubric. Relative to Carl Rogers psychotherapy transcripts, PsyCogSim showed higher ratings for embodied affect tracking and core shame/fraud/failure schema salience, while Rogers transcripts showed higher ratings for in-session dyadic salience, childhood or origin linkage, narrative breadth, and corrective or disconfirming interpersonal moments. These findings may reflect differences in therapeutic orientation, session duration, interviewer behavior, historical context, and the contrast between human psychotherapy sessions and generated psychiatric interviews. They should not be interpreted as evidence that either corpus is globally more realistic, therapeutic, or clinically useful.

The comparisons with PsyCo Diagnosis and NPR transcripts require additional caution. These corpora differed from PsyCogSim in native language (Mandarin for PsyCo Diagnosis), conversational purpose, source construction, interviewer style, transcript length, and clinical context. PsyCogSim received higher rubric ratings than PsyCo Diagnosis in all 11 dimensions and NPR in 9 of 11 dimensions; no corrected evidence of a difference was observed relative to NPR for sustained problem focus or corrective or disconfirming interpersonal moments. These results are consistent with PsyCogSim’s design as an extended psychiatric interview simulation that emphasizes affective, relational, developmental, and functional material. They should not be interpreted as evidence that PsyCogSim is globally more realistic, therapeutic, clinically useful, or safer than either comparator corpus.

Repeated evaluator runs at temperature 0.2 produced high ordinal Krippendorff’s alpha across all rubric dimensions. This finding indicates that the evaluator applied the rubric consistently under the tested settings and supports the use of median aggregation as a pragmatic summary of repeated ratings. However, repeatability is not equivalent to validity [31]. A stable LLM evaluator may still reflect prompt-specific, formatting-related, length-related, or stylistic preferences that do not correspond to judgments made by clinicians, trainees, or patients [36,37]. Independent human-rater studies are therefore needed before the rubric can be used as evidence of clinical quality.

## 4.5 Limitations

Several limitations should guide interpretation of these findings. First, the primary outcomes were generated by an LLM evaluator using a study-specific rubric. The high agreement across repeated evaluations demonstrates stability under the tested configuration, but it does not establish that the evaluator measured the intended clinical and narrative constructs correctly or that its ratings would agree with clinicians, trainees, or individuals with lived experience. LLM evaluators may be affected by transcript length, format, wording, verbosity, and other stylistic features [36,37]. Although the evaluator model was distinct from the generation model, automated evaluations may still reflect model-family or stylistic preferences that are not captured by the study rubric. LLM judges can favor outputs with familiar linguistic and structural characteristics, which may affect subjective quality assessments independently of the clinical value of the content [38].

Second, the experimental manipulation was bundled. The CM and non-CM conditions differed not only in formulation-oriented instructions but also in access to CM-derived historical information. The study therefore estimates the effect of the full CM-conditioned workflow within this experimental system with transcript ratings rather than the isolated effect of cognitive formulation. Component-level ablation studies will be needed to determine which elements of the workflow contribute to individual transcript properties.

Third, some rubric dimensions overlap conceptually with material explicitly represented in the CM condition. Functional specificity and core shame/fraud/failure schema salience, for example, are closely related to information encoded in the formulation-oriented inputs. This alignment may favor the CM condition on these [31]. Future studies should include evaluation measures developed independently of the generation prompts and should test whether the same pattern appears under human ratings and alternative evaluator models.

Fourth, the study used only 24 synthetic patient profiles, of which 22 represented major depressive disorder and only 2 represented generalized anxiety disorder (100 additional profiles are included in the supplemental material). The findings should therefore be interpreted primarily as evidence from a depression-dominated synthetic-profile set rather than as a balanced evaluation across diagnoses. Patient-profile random effects showed meaningful residual heterogeneity for several dimensions, suggesting that baseline transcript properties varied across profiles even after adjustment for condition, evaluator temperature, and observed length. Fifth, observed transcript length was associated with ratings in most dimensions. Although the models adjusted for turn count, longer sessions naturally provide more opportunities to include relational, developmental, and functional material. LLM evaluators may also exhibit verbosity bias, in which longer responses or transcripts receive higher ratings even when the additional content does not represent greater depth or quality [34,37]. This possibility may have influenced both the primary analyses and the external comparisons.

Finally, the external corpora were contextual comparators rather than matched clinical benchmarks. The Carl Rogers, PsyCo Diagnosis, and NPR transcripts differed from PsyCogSim in source context, language, period, interviewer behavior, conversational purpose, session length, and sample size. The study also did not evaluate diagnostic accuracy, safety, risk assessment, privacy, user trust, or real-world educational benefit. PsyCogSim should therefore not be used for clinical decision-making or patient-specific recommendations without extensive independent validation [39].

## 4.6 Future Directions

A priority for future work is validation of the rubric against ratings from multiple independent clinical raters. Such studies should examine agreement between LLM and human evaluations, assess whether each dimension is meaningful for the intended use case, and determine whether rubric scores relate to outcomes relevant to training, research, or system evaluation [31].

A second priority is component-level ablation. Future experiments should independently vary cognitive beliefs, triggers, coping patterns, relationship sensitivities, developmental information, and CM-derived history fields. This would clarify whether particular components are responsible for sustained problem focus, affective detail, relational integration, or other transcript properties. Evaluation should also be repeated across model families and with procedures designed to audit length, style, and source-related scoring biases. We have intentionally constructed PsyCogSim in a modular manner and with all source code made available to ensure that such additional investigations can be made by others in the field. It will also be important to test practical downstream outcomes. For example, future work could examine whether formulation-conditioned simulations improve interviewer training, support reproducible method development, or provide more informative benchmarks for dialogue systems. Any extension toward clinical-facing use should include explicit safety, fairness, bias, privacy, and misuse assessments [35,40].

### 4.7 Conclusion

CM-conditioned PsyCogSim transcripts received higher ratings on most predefined dimensions of psychological and narrative organization than matched non-CM transcripts. Within the present generation and evaluation framework, the CM-conditioned workflow supported stronger links among current concerns, relationships, developmental material, affective experience, coping, functional consequences, and self-evaluative themes across extended synthetic psychiatric interviews.

### Data Availability

Derived transcript-level evaluation data, analysis-ready tables, and materials necessary to reproduce the reported statistical analyses are available at [GitHub]. The expanded synthetic patient profiles and profile-derived source materials are access controlled because they were developed from access-restricted Patient Psi materials and are therefore not publicly redistributed. Access may be considered upon reasonable request, subject to the applicable data-use and licensing conditions. External comparator transcripts remain available through their original sources and are subject to their respective access and licensing terms.

### Code Availability

Code used for transcript-generation orchestration, evaluation, statistical analysis, and figure generation is available at https://github.com/ubcbraincircuits/synthetic-patient-v2 under the Apache 2.0 license. Full model identifiers, prompts, configuration files, and execution instructions are provided in the repository and Supplementary Information.

# Supplementary Information

## 1. Profile Generation

### 1.1 Patient Profile

#### 1.1.1 Profile Fields

PsyCogSim profiles consist of the following fields:

**Identity:**

| | | | |
|---|---|---|---|
| Age | Gender | Ethnicity | Marital Status |
| Sexual Orientation | Children | Grandchildren | Name |
| Education | Occupation | | |

**Clinical Profile:**

| | |
|---|---|
| Disorder | Patient Type (eg. anxious, avoidant, withdrawn) |
| Intake summary | Starting Emotions (eg. sadness, guilt, shame) |

**Cognitive Model:**

| | | |
|---|---|---|
| Helpless Beliefs | Unlovable Beliefs | Worthless Beliefs |
| Intermediate Beliefs | Trigger | Automatic Thoughts |
| Coping Strategies | Behavior | Impact |

**Background and History:**

| | | | |
|---|---|---|---|
| Canonical Facts | Childhood History | Education History | Occupation History |
| Relationship History | Medical History | Personal History | Family Tree |
| Timeline | Session History | Vignette | |

### 1.1.2 List of LLM generated, fixed-set sampled, and demographic sampled fields

Demographic sampled fields:

| | | | |
|---|---|---|---|
| Age | Gender | Ethnicity | Marital Status |
| Sexual Orientation | Children | Grandchildren | Education (level sampled) |
| Occupation (level sampled) | | | |

Fixed-set sampled

| | | | |
| --- | --- | --- | --- |
| Disorder | Patient type | Starting emotions | Helpless Beliefs |
| Unlovable Beliefs | Worthless beliefs | Education (exact) | Occupation (exact) |

LLM Generated

| | | | |
| --- | --- | --- | --- |
| Intake summary | Intermediate beliefs | Trigger | Automatic thoughts |
| Coping strategies | Behavior | Impact | Canonical facts |
| Childhood history | Education history | Occupation history | Relationship history |
| Medical history | Personal history | Family tree | Timeline |
| Session history | Vignette | | |

### 1.2 Generation Prompts

The profile generation prompts are available at: Generation Prompts

### 1.3 Dataset of all Profiles

The dataset of all profiles is available at: Patient Dataset

### 1.4 Seed fields from Patient Psi

The fields used as seed fields available in the original Patient Psi dataset are:

| | | | |
| --- | --- | --- | --- |
| Name | Patient type | Patient history | Belief set (core+intermediate) |
| Coping strategies | Situation | Automatic thoughts | Emotions |
| Behavior | | | |

## 2. Response Model

### 2.1 Patient response prompts

The prompts are available at: Patient Response Prompts

## Cognitive model

The cognitive model instruction set included in CM patient responses is available at: CM_BLOCK

### 2.2.1 Interviewer response prompts

The prompts for configuration B (active) are available at: Interviewer Response Prompts
The prompts for configuration A are available at: Config A Response Prompts

### 2.2.2 Interviewer configuration A vs B

As mentioned in the manuscript, two interviewer configurations were initially used. Configuration B adds stronger controls over what the interviewer asks, not just how naturally it is phrased.

- **Planner fidelity:** B explicitly requires following the planner’s intended topic, specificity, and pressure level; A is less explicit.
- **Less generic therapy talk:** B prevents replacing concrete planner targets (events, people, tasks, coping, consequences, history) with broad feelings questions.
- **More varied interviews:** B explicitly aims to prevent a uniform empathic/inward-looking style across cases.
- **Stronger anti-repetition:** B specifically discourages repeatedly mining shame, failure, emptiness, fraudulence, or disappearing.
- **More state-sensitive:** B adds “activation” to the patient-state factors.
- **More transition options:** B allows a simple bridge between domains as a valid interviewer move.
- **Feedback check:** B adds “weak planner fidelity” as a revision target.

In short, A prioritizes natural dialogue; B prioritizes natural dialogue plus structured adherence to the planned clinical inquiry.

## 2.3 Summary prompts

The prompts are available at: Summary Prompts

# 3. Generation settings

The model was hosted using vLLM on Linux on a single NVIDIA 6000 PRO Blackwell MAX-Q Workstation Edition 96GB GPU part of a 3-gpu configuration. The model weights were loaded from https://huggingface.co/google/gemma-4-31B-it .

Model and server attributes:
Total parameters: 30.7B
Layers: 60
Sliding Window: 1024 tokens
Context Length: 256K tokens
Vocabulary Size: 262K
Dtype: bfloat16
Cuda compilation tools: release 13.1, V13.1.115
Build cuda_13.1.r13.1/compiler.37061995_0
Token batching limit: 4096

# 4. Evaluation

## 4.1 Evaluation prompts and patient anchors

The prompts are available at: Eval Prompts

Patient anchors used in the evaluation prompts:

| | | | |
| --- | --- | --- | --- |
| Patient name | Age | Gender | Orientation |
| Disorder | Type | Situation | Base Emotions |

## 4.2 Scoring criteria

All evaluation prompts were given the following (or equivalent) instructions in their prompts:

Allowed labels:
- Absent
- Partial
- Clear
- Strong

Scoring anchors:
- Absent: no stable central concern; the transcript feels scattered or disconnected.
- Partial: a central concern appears but is inconsistently maintained or repeatedly lost.
- Clear: a central concern is maintained for most of the session, even if there are some side branches.

| |
| --- |
| - Strong: the whole session is tightly organized around one coherent concern, with side branches clearly linked back to it. |

# 5. Additional Results

## 5.1 Results for CM to Non-CM odds ratios

| Eval | Odds ratio | OR 95% CrI Lower | OR 95% CrI Higher | Posterior Probability Positive |
| --- | --- | --- | --- | --- |
| T1 | 15.29026344 | 3.611692854 | 98.05327009 | 1 |
| T2 | 7.38394595 | 4.092104787 | 13.59748276 | 1 |
| T3 | 2.255500547 | 1.549783856 | 3.304886626 | 1 |
| T4 | 2.320429814 | 1.671821732 | 3.250038748 | 1 |
| T5 | 3.097361695 | 2.183591973 | 4.393108637 | 1 |
| T6 | 1.779323459 | 1.238824076 | 2.577054252 | 0.999 |
| T7 | 2.788232163 | 1.87291252 | 4.192030842 | 1 |
| T8 | 2.252045882 | 1.612893956 | 3.144219819 | 1 |
| T9 | 1.43744557 | 0.884450352 | 2.350661436 | 0.928625 |
| T10 | 5.717048412 | 3.672127622 | 9.074548889 | 1 |
| T11 | 4.398270849 | 2.941256769 | 6.628543678 | 1 |

## 5.2 Results for evaluator temperature association

| Eval | Odds ratio | OR 95% CrI Lower | OR 95% CrI Higher | Posterior Probability Positive |
|---|---|---|---|---|
| T1 | 1.576452985 | 0.537913083 | 4.689103419 | 0.7965 |
| T2 | 1.120917286 | 0.662048311 | 1.907859638 | 0.6615625 |
| T3 | 0.936135446 | 0.64524998 | 1.360525116 | 0.3611875 |
| T4 | 0.944321437 | 0.685473461 | 1.301569188 | 0.3624375 |
| T5 | 1.08706274 | 0.782405363 | 1.515448621 | 0.68675 |
| T6 | 0.904855158 | 0.628514429 | 1.291128825 | 0.298625 |
| T7 | 0.927483765 | 0.62882082 | 1.358923779 | 0.35 |
| T8 | 1.073499405 | 0.769994019 | 1.487800061 | 0.66575 |
| T9 | 0.713071663 | 0.434563714 | 1.160756019 | 0.08825 |
| T10 | 1.128590822 | 0.750174369 | 1.696226872 | 0.721875 |
| T11 | 1.060550258 | 0.724853498 | 1.546378519 | 0.614125 |

### 5.3 Results for patient profile clustering

Patient profile ID was included as a random intercept to account for clustering of transcripts generated from the same profile. The random-intercept standard deviation quantifies residual variation in baseline ordinal rating propensity across profiles after adjustment for condition, evaluator temperature, and observed transcript length. Larger values indicate greater between-profile heterogeneity on the latent cumulative-logit scale.

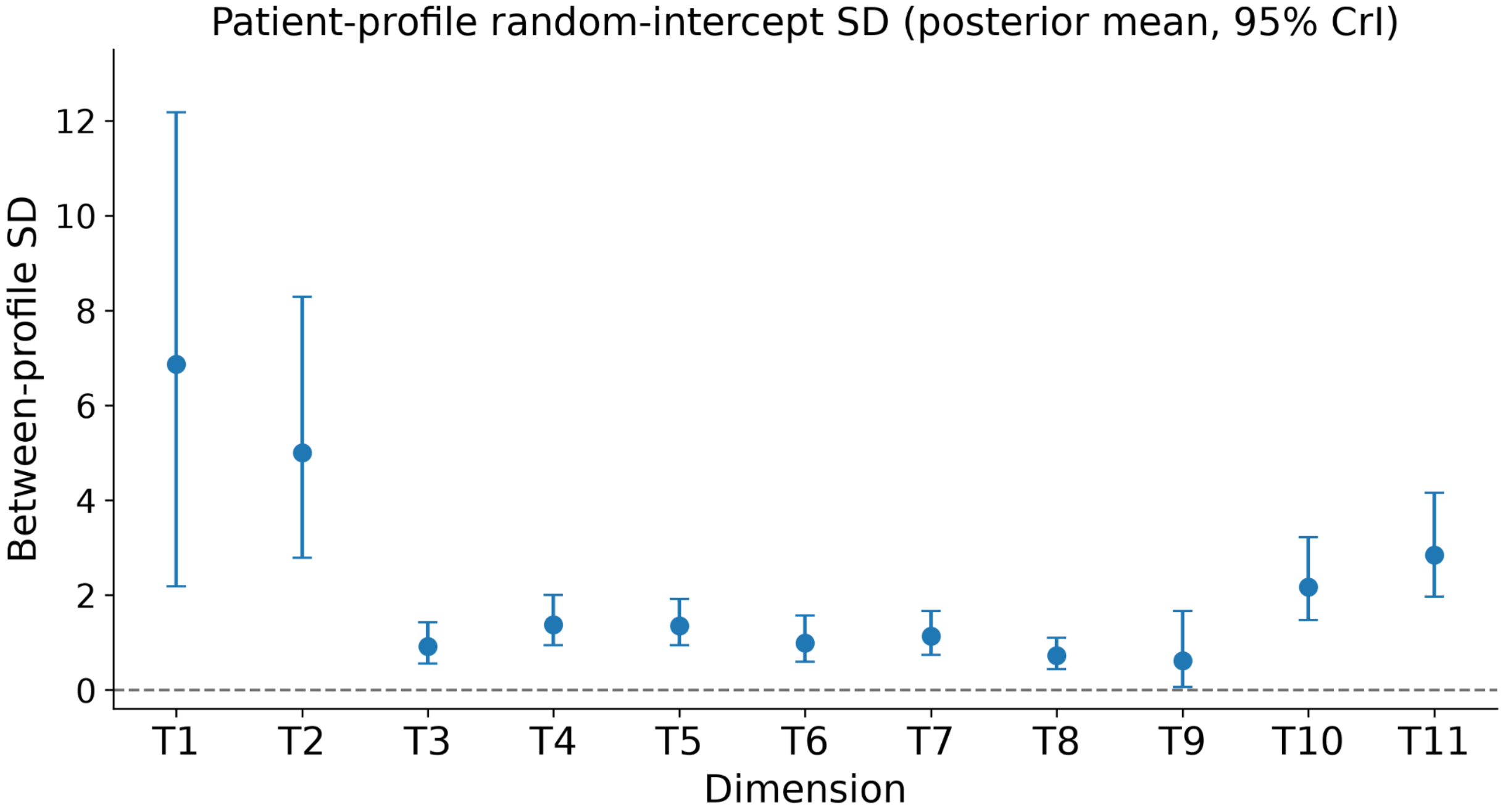

***Supplementary Figure 1: Patient profile clustering standard deviations for evaluator dimensions with 95% CrI.*** Estimated profile-level heterogeneity was greatest for T1 Sustained Problem Focus (SD 6.87, 95% CrI 2.18-12.17) and T2 Relational Role Integration (SD 5.00, 95% CrI 2.78-8.29). It was also comparatively large for T11 Core Shame/Fraud/Failure Schema Salience (SD 2.85, 95% CrI 1.96-4.16) and T10 Functional Specificity and External Stakes (SD 2.17, 95% CrI 1.47-3.22). The remaining dimensions showed lower estimated profile-level heterogeneity, with posterior mean SDs ranging from 0.62 for T9 Corrective or Disconfirming

Interpersonal Moment to 1.37 for T4 Childhood or Origin Linkage (Supplementary Figure 1). Exact posterior mean SDs and 95% credible intervals are reported in supplementary section X.

## 6. Code

All code, prompts and datasets are available at: GitHub Repo